\pdfoutput=1
\documentclass[10pt,journal]{IEEEtran}
\usepackage[T1]{fontenc}
\usepackage[utf8]{inputenc}
\usepackage{amsmath,amssymb,bm}
\usepackage{graphicx}
\usepackage{booktabs,array,tabularx}
\usepackage{xcolor}
\newcolumntype{Y}{>{\centering\arraybackslash}X}
\usepackage[caption=false,font=footnotesize]{subfig}
\usepackage{cite}
\usepackage{xspace}
\usepackage{fix-cm}
\usepackage[hidelinks]{hyperref}
\hypersetup{
  pdftitle={ARISA: Adaptive Residual Image Sampling Architecture for UAV LiDAR Point Cloud Segmentation},
  pdfauthor={Saqib Alam Ansari, Jaya Sreevalsan-Nair, Atef Abdrabou},
  pdfsubject={Multimodal RGB-LiDAR fusion for point cloud semantic segmentation for UAV remote sensing},
  pdfkeywords={UAV LiDAR, RGB-LiDAR fusion, point-cloud segmentation, adaptive deformable sampling},
}

\newsavebox{\imgbox}

\newcommand{\method}{ARISA\xspace}
\newcommand{\p}{\mathbf{p}}
\newcommand{\M}{\mathbf{M}}

\newcommand{\DeltaP}{\boldsymbol{\Delta}}
\newcommand{\IoU}{\operatorname{IoU}}

\newcommand{\commenttxt}[1]{}

\newcommand{\nfg}{\ensuremath{\mathrm{N}_{\mathrm{fg}}}}
\newcommand{\mioufg}{\ensuremath{\mathrm{mIoU}_{\mathrm{fg}}}}

\begin{document}
\title{ARISA: Adaptive Residual Image Sampling Architecture for UAV LiDAR Point Cloud Semantic Segmentation Using Multimodality}
\author{
\IEEEauthorblockN{Saqib Alam Ansari and Jaya Sreevalsan-Nair} \\
\IEEEauthorblockA{
Graphics-Visualization-Computing Lab, \\
International Institute of Information Technology, Bangalore, \\
Karnataka 560100, India. \\
saqib.ansari@iiitb.ac.in; jnair@iiitb.ac.in} \\\vspace{1em}
\IEEEauthorblockN{Atef Abdrabou*\thanks{*Corresponding Author}} \\
\IEEEauthorblockA{
Electrical and Communication Engineering Department, College of Engineering, \\
United Arab Emirates University, \\
Al Ain, United Arab Emirates. \\
atef.abdrabou@uaeu.ac.ae}}
\maketitle

\begin{abstract}
UAV LiDAR and its co-registered RGB imagery provide geometric structure and complementary appearance cues, respectively. Point-level fusion usually samples the image at one calibrated projection in metric space, but the fusion can misregister a point with an adjacent surface near inter-class boundaries and occlusions. We propose an Adaptive Residual Image-Sampling Architecture, ARISA, for LiDAR point cloud segmentation in which the initial fused RGB image--LiDAR point multimodal feature predicts a bounded offset for a second bilinear read from a shared image feature map. A scalar-weighted residual update integrates the new feature without another image-encoder pass. ARISA is a lightweight model that attains foreground mIoUs of 0.784 on UAVScenes and 0.705 on simulated SynDrone. Test-time interventions and boundary-distance analysis show that ARISA uses its point-specific offsets most discriminatively near semantic boundaries.
\end{abstract}

\begin{IEEEkeywords}
UAV LiDAR, RGB--LiDAR fusion, semantic segmentation, aerial remote sensing, deformable sampling, lightweight networks.
\end{IEEEkeywords}

\section{Introduction}
Unmanned aerial vehicles (UAVs) equipped with LiDAR and cameras provide complementary observations for mapping urban infrastructure, vegetation, and land cover. LiDAR captures geometric structure in metric space, and its co-registered RGB images use texture information for discriminating surfaces with similar geometry. Point-level fusion transfers this information by projecting each LiDAR point into the image and attaching the feature at its calibrated location~\cite{vora2020pointpainting}. Point-wise fusion has also been used to adaptively weight image semantics for enhancing LiDAR point features in 3D object detection~\cite{huang2020epnet}. Related multimodal segmentation methods fuse the two modalities through residual-based modules~\cite{zhuang2021pmf}, use image priors during training to assist LiDAR segmentation~\cite{yan2022twodpass}, or address the limited field-of-view overlap between the sensors~\cite{li2023mseg3d}.

A direct projection, however, does not guarantee that the sampled image feature describes the same physical surface as the LiDAR point. This issue is especially relevant in regions near inter-class/object boundaries, thin structures, and occlusion edges. A small projection discrepancy can move the image read across a semantic boundary, attaching an appearance descriptor from a neighbouring object. Effective alignment of LiDAR and camera features has also been identified as a key challenge in 3D object detection~\cite{li2022deepfusion}. More elaborate image encoders or cross-modal decoders may increase representational capacity, but they also add parameters and computation. A targeted mechanism that adapts the local image read for each point offers a different trade-off. Learned sampling offsets, as used in deformable convolution~\cite{dai2017deformable}, provide a basis for such adaptation.

We address the gap in LiDAR semantic segmentation using multimodal data with \method, a compact point-wise RGB--LiDAR network that refines image sampling after an initial point--image fusion. The calibrated projection first provides an image descriptor. The fused point--image feature then predicts a bounded two-dimensional displacement, and a second bilinear read is taken from the same image feature map. A scalar-weighted residual update incorporates the additional descriptor while preserving the first fused representation. The image encoder is therefore evaluated once per frame, even though each point receives two image reads.

The central design choice is to make the second sampling decision point-conditioned. It is not an image-wide offset field and is not intended to estimate or replace the physical camera--LiDAR calibration. Instead, the offset predictor uses the initial point geometry and sampled appearance jointly to select a nearby visual feature that is more consistent with the point's semantic context.

The contributions of this work are:
\begin{enumerate}
  \item A compact RGB--LiDAR segmentation network with 0.48M parameters that achieves higher foreground mIoU than the evaluated multimodal baselines on the reported UAV benchmarks, including heavyweight models.
  \item A point-conditioned two-phase image-sampling mechanism in which the initial fused feature predicts a bounded second read from a shared image feature map, followed by a learnable scalar-weighted residual update.
\end{enumerate}

We present an evaluation on real UAVScenes~\cite{wang2025uavscenes} and simulated SynDrone data~\cite{rizzoli2023syndrone}, with baseline comparisons, component ablations, per-class analysis, qualitative examples, and an analysis of how offset interventions relate to semantic boundaries. Our study focuses on camera-visible LiDAR points because the proposed fusion path requires an image correspondence. Accordingly, the reported multimodal metrics describe the in-field-of-view points rather than the entire raw LiDAR cloud. The UAVScenes test flights are held out from training and validation and cover the four named environments of the dataset, and the SynDrone evaluation uses one simulated town and weather condition.

\section{Related Work}
Prior work relevant to \method falls into three areas: (i) point-cloud semantic segmentation, (ii) RGB--LiDAR, also referred to as camera--LiDAR, fusion, and (iii) efficient visual feature extraction with adaptive sampling.

\subsection{Point-Cloud Semantic Segmentation}
Point-cloud segmentation methods differ in how they represent local geometry and aggregate context. PointNet processes unordered points directly, while PointNet++ introduces hierarchical neighborhood grouping to capture local structures at multiple scales~\cite{qi2017pointnet,qi2017pointnetplusplus}. KPConv defines spatially structured kernels in neighborhoods of points, and RandLA-Net combines random sampling with aggregation of lightweight local features for large sets of points~\cite{thomas2019kpconv,hu2020randlanet}. Point Transformer and later point-transformer variants use attention to model interactions among points~\cite{zhao2021pointtransformer,wu2024ptv3}. Sparse voxel and point--voxel methods, including MinkowskiNet and SPVCNN, provide alternative representations for efficient 3-D processing~\cite{choy2019minkowski,tang2020spvnas}. For airborne LiDAR and related point-cloud segmentation tasks, adaptive multiscale feature extraction and bidirectional multiscale attention have also been investigated to improve geometric feature representation~\cite{singh2022adaptive,zhou2024pointbimssc}.

 These methods are developed for any point cloud and have been applied to LiDAR point clouds. These approaches strengthen the geometric context through neighborhoods, voxel structures, or point interactions. \method makes a different design choice specific to LiDAR point clouds: its point stream is a compact geometric descriptor per point based on centered metric coordinates, without an explicit 3-D neighborhood search. The complementary contextual signal is obtained from the co-registered image feature map. This choice keeps the geometric branch compact and assigns contextual reasoning to the image stream, where the point-conditioned second read refines the visual correspondence. Thus, \method is exclusively designed for RGB--LiDAR datasets.

\subsection{RGB--LiDAR Fusion}
Multimodal segmentation uses calibration to transfer information between camera and LiDAR observations. Extending to RGB--LiDAR datasets, PointPainting projects image-derived semantic scores onto 3-D points, while PMNet studies point-wise fusion for aerial point-cloud segmentation~\cite{vora2020pointpainting,poliyapram2019a}. 2DPASS transfers 2-D priors to LiDAR segmentation, and IKD-Net combines aerial imagery and LiDAR for land-cover segmentation~\cite{yan2022twodpass,wang2023a}. Cross-modal learning has also been investigated in driving-scene settings, including xMUDA and MSeg3D~\cite{jaritz2020xmuda,li2023mseg3d}. These methods differ in their fusion operators, training procedures, and inference pathways; the present comparisons should therefore be interpreted under the evaluation protocols described in Section~\ref{sec:setup} rather than as a controlled isolation of a single architectural component.

The UAVScenes benchmark provides synchronized UAV camera and LiDAR observations with semantic labels, supporting point-wise multimodal analysis under real aerial viewing conditions~\cite{wang2025uavscenes}. SynDrone provides paired observations generated in the CARLA simulator and offers a complementary synthetic benchmark~\cite{rizzoli2023syndrone}. These two datasets allow evaluation on real and simulated aerial scenes, although the reported protocols cover only the specified environments and splits.

\subsection{Efficient Visual Features and Adaptive Sampling}
Inverted residual blocks were introduced as an efficient convolutional design in MobileNetV2 and further developed for mobile inference in MobileNetV3~\cite{sandler2018mobilenetv2,howard2019mobilenetv3}. Squeeze-and-Excitation provides lightweight channel recalibration, Group Normalization supports training with modest batch sizes, and Feature Pyramid Networks combine features from multiple resolutions~\cite{hu2018squeeze,wu2018group,lin2017fpn}. \method uses these established components to produce a shared image feature map at half input resolution. Here, the novelty is not the individual convolutional blocks, but how their output is sampled for each LiDAR point.

Deformable convolution learns spatial offsets for feature sampling, allowing convolutional operations to adapt their sampling locations~\cite{dai2017deformable}. \method applies a related sampling principle at the point--image interface. Each offset is predicted from the fused descriptor of one LiDAR point, so the displacement depends on both its metric feature and the appearance observed at the calibrated projection. This differs from predicting a shared or image-wide offset field. The bounded displacement is intended for local feature selection, not for correcting large calibration errors.

Finally, the training objective in \method includes a Lov\'asz--Softmax term, which provides a surrogate aligned with intersection-over-union optimization and complements point-wise cross-entropy~\cite{berman2018lovasz}. These components are used as established building blocks within the architecture rather than presented as independent methodological contributions.

\section{Workflow of ARISA}
This section describes the \method workflow and its data flow, beginning with camera--LiDAR projection and point selection, then detailing the image and geometric feature streams, two-phase sampling, residual integration, and training objective.

\begin{figure*}[!t]
\centering
\includegraphics[width=\textwidth]{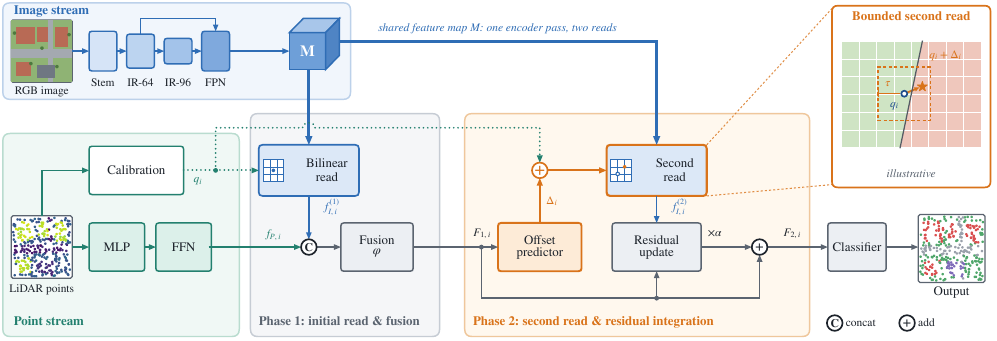}
\caption{The data flow of \method. The calibrated projection supplies the initial image read. The first fused point--image feature predicts a bounded offset for a second read from the same image feature map. A scalar-weighted residual update combines the two reads before point-wise classification.}
\label{fig:architecture}
\end{figure*}

\subsection{Architecture Overview}
For each camera-visible LiDAR point, \method constructs a geometric descriptor and samples an image descriptor from a shared feature map. The first point--image fusion forms an intermediate representation. A point-conditioned offset predictor then selects a second image location, and a residual block integrates the second read before point-wise classification. Fig.~\ref{fig:architecture} illustrates the complete data flow.

The architecture separates image encoding from point-wise fusion. The image encoder is executed once for each RGB frame. Multiple LiDAR points then sample the resulting feature map at their calibrated coordinates and at their learned displaced coordinates. Consequently, the second read adds point-conditioned visual evidence without requiring a second image-encoder pass.

\subsection{Camera--LiDAR Projection}
Let $\mathbf{I}\in\mathbb{R}^{3\times H\times W}$ denote an RGB image and let $\p_i=[X_i,Y_i,Z_i]^\top\in\mathbb{R}^3$ be a LiDAR point in the LiDAR sensor frame. The calibrated extrinsic transform maps the point to the camera frame:
\begin{equation}
  \p_{i}^{c}=\mathbf{R}\p_i+\mathbf{t} = [x_{ic},y_{ic},z_{ic}]^\top,
  \label{eq:extrinsic}
\end{equation}
where $i$ indexes the LiDAR points, $H$ and $W$ denote the original image height and width, respectively, and $\mathbf{R}\in\mathbb{R}^{3\times3}$ and $\mathbf{t}\in\mathbb{R}^{3}$ denote the LiDAR-to-camera
rotation matrix and translation vector, respectively. For $z_{ic}>0$, the normalized coordinates are $x_i=x_{ic}/z_{ic}$ and $y_i=y_{ic}/z_{ic}$. With radial coefficients $(k_1,k_2,k_3)$ and tangential coefficients $(p_1,p_2)$, the distortion model is:
\begin{align}
 r_i^2 &= x_i^2+y_i^2,\\
 \rho_i &= 1+k_1r_i^2+k_2r_i^4+k_3r_i^6,\\
 x_{id} &= x_i\rho_i+2p_1x_iy_i+p_2(r_i^2+2x_i^2),\\
 y_{id} &= y_i\rho_i+p_1(r_i^2+2y_i^2)+2p_2x_iy_i.
\end{align}
Here, $r_i$ denotes the radial distance from the origin of the normalized image plane, $\rho_i$ is the radial distortion factor, and $(x_{id},y_{id})$ are the distorted normalized coordinates. The corresponding native image coordinates $(u_i,v_i)$ are:
\begin{equation}
 u_i=f_xx_{id}+c_x,\qquad v_i=f_yy_{id}+c_y,
 \label{eq:pinhole}
\end{equation}
where $(f_x,f_y)$ and $(c_x,c_y)$ denote the focal lengths and principal-point coordinates in pixels, respectively. The camera field-of-view mask is defined as:
\begin{equation}
 \mathcal{V}_i=(z_{ic}>0.1)\land(0\leq u_i<W)\land(0\leq v_i<H).
 \label{eq:fov}
\end{equation}
Here, $\mathcal{V}_i$ denotes the visibility condition for point $i$, with a minimum camera-frame depth of $0.1$~m. Only points satisfying this condition enter the multimodal input and evaluation.

The RGB image is resized to $S\times S$, with $S=256$. Continuous projection coordinates are mapped to the resized image grid as:
\begin{equation}
 u_{is}=(S-1)\frac{u_i}{W},\qquad
 v_{is}=(S-1)\frac{v_i}{H}.
 \label{eq:resize}
\end{equation}
The coordinates remain continuous; they are not rounded to integer pixels. They are normalized to $[-1,1]^2$ for bilinear sampling from the half-resolution feature map. The implementation uses border padding with a valid normalized coordinate range. Retained points are centered using the centroid of the complete camera-visible set before any fixed-size point sample is drawn.

\subsection{Point Selection and Geometric Feature Stream}
The number of camera-visible points varies between frames. During training, each frame is reduced to a fixed budget of 4,096 points using a $32\times32\times16$ voxel grid: one point is selected from each occupied voxel, and any remaining samples are drawn randomly from the in-field-of-view pool. The centroid is computed before this reduction, so the point coordinates are centered with respect to the complete visible cloud rather than the selected subset. At inference, all camera-visible points are processed in non-overlapping chunks of 4,096, and predictions are written back to their original point indices.

For point $i$, let $\p_i'$ denote its centered metric XYZ coordinate. A shared point-wise $1\times1$ multilayer perceptron maps it to a 128-dimensional feature:
\begin{equation}
 \mathbf{h}_i=\operatorname{MLP}(\p_i')\in\mathbb{R}^{128}.
\end{equation}
A point-wise feed-forward block with an expansion ratio of two provides a residual update:
\begin{equation}
 \mathbf{f}_{P,i}=\mathbf{h}_i+\operatorname{FFN}(\mathbf{h}_i),
 \label{eq:pointfeature}
\end{equation}
where $\operatorname{FFN}(\cdot)$ denotes a point-wise feed-forward network with layer normalization and Gaussian Error Linear Unit (GELU) activation. The resulting feature $\mathbf{f}_{P,i}\in\mathbb{R}^{128}$ represents the geometric descriptor of point $i$. No explicit 3D neighborhood graph or point-to-point attention matrix is constructed. The point branch therefore supplies a compact metric descriptor, while local appearance and broader semantic cues are obtained from the image stream.

\subsection{Image Feature Stream}
The visual stream maps the resized RGB image to a 128-channel feature map at half the input resolution. A stem produces 64 channels at a spatial resolution of $S/2\times S/2$. Inverted-residual stages operate at 64 and 96 channels, respectively. Each block uses an expansion ratio of two, a depthwise $7\times7$ convolution, Squeeze-and-Excitation recalibration, Group Normalization, and Sigmoid Linear Unit (SiLU) activation~\cite{sandler2018mobilenetv2,hu2018squeeze,wu2018group}.

A top-down feature-pyramid merge combines the two stage outputs, followed by depthwise $3\times3$ smoothing~\cite{lin2017fpn}. The resulting shared feature map is:
\begin{equation}
 \M\in\mathbb{R}^{C\times S/2\times S/2},
 \label{eq:imagemap}
\end{equation}
where $C=128$ denotes the number of feature channels and $S=256$ denotes the resized image dimension. The resulting feature map has dimensions $128\times128\times128$, corresponding to channels, height, and width, respectively. The image stream accounts for 291,168 parameters, approximately 61\% of the complete model. Its role is to provide a dense, shared visual representation rather than to predict point labels independently.

\subsection{Phase 1: Initial Image Read and Fusion}
Let $\mathbf{q}_i=(u_{is},v_{is})$ denote the calibrated projection of point $i$ in resized-image coordinates. The subscript $s$ denotes coordinates in the resized image at index $i$. The initial image descriptor is:
\begin{equation}
 \mathbf{f}_{I,i}^{(1)}=\mathcal{B}(\M,\mathbf{q}_i),
 \label{eq:firstread}
\end{equation}
where $\mathcal{B}(\cdot,\cdot)$ denotes bilinear sampling from the shared image feature map $\M$ using normalized sampling coordinates and border padding. The resulting descriptor $\mathbf{f}_{I,i}^{(1)}\in\mathbb{R}^{128}$ represents the appearance at the calibrated projection.

The point and image descriptors are concatenated and projected to a 128-dimensional fused representation:
\begin{equation}
 \mathbf{F}_{1,i}=\phi\left(
 [\mathbf{f}_{P,i};\mathbf{f}_{I,i}^{(1)}]\right),
 \label{eq:firstfusion}
\end{equation}
where $[\cdot\,;\cdot]$ denotes channel-wise concatenation and $\phi:\mathbb{R}^{256}\rightarrow\mathbb{R}^{128}$ denotes a point-wise $1\times1$ projection followed by layer normalization and GELU. The initial fused feature $\mathbf{F}_{1,i}$ contains both the metric point descriptor and the appearance at its calibrated location, and conditions the second sampling decision.

\subsection{Phase 2: Point-Conditioned Sampling and Residual Integration}
\paragraph{Offset prediction}
A point-wise predictor $g$ with widths $128\rightarrow64\rightarrow2$ maps the initial fused representation to a two-dimensional displacement:
\begin{equation}
 \DeltaP_i=\tau\tanh(g(\mathbf{F}_{1,i})),\qquad \tau=3,
 \label{eq:offset}
\end{equation}
where $\DeltaP_i=(\Delta u_i,\Delta v_i)$ denotes the predicted horizontal and vertical displacements in resized-image pixels. The element-wise hyperbolic tangent function bounds each displacement component within $[-\tau,\tau]$. The bound $\tau=3$ pixels per axis was empirically selected as the best-performing value on the validation set. This corresponds to 1.5 cells per axis on the half-resolution feature map, with an upper bound of $3\sqrt{2}\approx4.24$ pixels on the Euclidean displacement magnitude. The bound keeps the second read local to the calibrated projection.

\paragraph{Second image read}
The displaced image descriptor is sampled from the same shared feature map:
\begin{equation}
 \mathbf{f}_{I,i}^{(2)}
 =\mathcal{B}(\M,\mathbf{q}_i+\DeltaP_i),
 \label{eq:secondread}
\end{equation}
where $\mathbf{f}_{I,i}^{(2)}\in\mathbb{R}^{128}$ denotes the image descriptor bilinearly sampled with border padding at the displaced location $\mathbf{q}_i+\DeltaP_i$. Bilinear sampling is differentiable with respect to the sampling coordinates, allowing the segmentation objective to train the offset predictor. Both reads use $\M$, avoiding a second image-encoder pass.

\paragraph{Residual integration}
The second image descriptor is concatenated with the initial fused representation and processed by a point-wise refinement block $h$:
\begin{equation}
 \mathbf{F}_{2,i}=\operatorname{LN}\left(
 \mathbf{F}_{1,i}+\alpha\,
 h([\mathbf{F}_{1,i};\mathbf{f}_{I,i}^{(2)}])
 \right),
 \label{eq:residual}
\end{equation}
where $h:\mathbb{R}^{256}\rightarrow\mathbb{R}^{128}$ maps the concatenated feature to a residual update, and $\operatorname{LN}(\cdot)$ denotes per-point layer normalization across the 128 feature channels. The learnable scalar $\alpha$ controls the contribution of the residual update and is initialized to 0.5. It converges to approximately 0.31 in the reported model.

A point-wise classifier maps the refined feature $\mathbf{F}_{2,i}\in\mathbb{R}^{128}$ to $\nfg+1$ class logits, corresponding to $\nfg$ foreground classes and one background class. Phase~2 contains 58,371 parameters, approximately 12.2\% of the complete model.

\subsection{Training Objective and Parameter Count}
The model is trained with class-weighted cross-entropy, a foreground Lov\'asz--Softmax term, and a penalty on the magnitude of the learned offsets:
\begin{equation}
 \mathcal{L}=\mathcal{L}_{\mathrm{CE}}
 +0.5\mathcal{L}_{\mathrm{Lov}}
 +0.01\,\mathbb{E}_{i}\left[\|\DeltaP_i\|_2^2\right].
 \label{eq:loss}
\end{equation}

Here, $\mathcal{L}_{\mathrm{CE}}$ denotes the class-weighted cross-entropy loss and $\mathcal{L}_{\mathrm{Lov}}$ denotes the foreground Lov\'asz--Softmax loss~\cite{berman2018lovasz}. The coefficients 0.5 and 0.01 control the relative contributions of the overlap objective and offset regularization, respectively.

The term $\|\DeltaP_i\|_2^2$ denotes the squared Euclidean magnitude of the predicted displacement. The expectation $\mathbb{E}_i[\|\DeltaP_i\|_2^2]$ represents its empirical mean over all sampled camera-visible points in a mini-batch, computed as:
\begin{equation*}
\mathbb{E}_{i}\left[\|\DeltaP_i\|_2^2\right]
=\frac{1}{BN}\sum_{b=1}^{B}\sum_{i=1}^{N}
\left(\Delta u_{b,i}^{2}+\Delta v_{b,i}^{2}\right),
\end{equation*}
where $B$ denotes the batch size and $N$ denotes the number of sampled points per frame. The terms $\Delta u_{b,i}$ and $\Delta v_{b,i}$ represent the horizontal and vertical displacements of point $i$ in frame $b$, respectively.

For class $c$, the cross-entropy weight is:
\begin{equation}
 w_c=\ln\left(1+
 \frac{\operatorname{median}(n)}{n_c+1}\right),
 \label{eq:classweight}
\end{equation}
where $n_c$ is the number of training points belonging to class $c$, and $n$ represents the vector of per-class training-point counts. The logarithmic weighting assigns greater importance to less frequent classes. The foreground Lov\'asz--Softmax term complements cross-entropy with a class-balanced overlap objective, while the offset penalty discourages unnecessarily large displacements and retains local sampling flexibility.

The trainable parameter count is 476,726. Table~\ref{tab:parameters} gives the module-level breakdown, corresponding to the value rounded to 0.48 million in the benchmark comparison.

\begin{table}[!t]
\centering
\caption{Module-level Breakdown of Trainable Parameters of \method.}
\label{tab:parameters}
\small
\setlength{\tabcolsep}{3.5pt}
\begin{tabularx}{\columnwidth}{@{}Y c Y c@{}}
\toprule
Component & Parameters & Component & Parameters\\
\midrule
Image stream & 291,168 & Offset predictor & 8,450\\
Point stream & 66,304 & Refinement block & 49,664\\
Initial fusion & 33,024 & Scalar/final LN & 257\\
Classifier & 27,859 & \textbf{Total} & \textbf{476,726}\\
\bottomrule
\end{tabularx}
\end{table}

\section{Implementation}
\label{sec:setup}
We evaluate \method on two UAV RGB--LiDAR benchmarks: (i) a real one, UAVScenes, and (ii) a simulated one, SynDrone. This section specifies the dataset partitions, metrics, and implementation protocol used for the quantitative comparisons and component analyses.

\subsection{Datasets and Partitions}
\textit{UAVScenes:} UAVScenes provides synchronized UAV RGB imagery, Livox Avia LiDAR scans, sensor calibration, and semantic labels across AMtown, AMvalley, HKairport, and HKisland \cite{wang2025uavscenes}. We use the interval-5 subset and split the data by flight sequence. Training contains 11,825 frames from eight sequences, validation contains 4,207 frames from four sequences, and testing contains 3,285 frames from four sequences. The third run from each geographic area is reserved for testing. These test flights are held out from training and validation, but they belong to the same four environments; the protocol therefore measures flight-level generalization within the observed sites, not transfer to unseen geography. The main UAVScenes task uses 18 foreground classes plus background.

\begin{table}[!t]
\centering
\caption{UAVScenes Flight-level Partition Used in the Experiments.}
\label{tab:split}
\small
\begin{tabularx}{\columnwidth}{@{}c Y c@{}}
\toprule
Split & Sequences & Frames\\
\midrule
Train & AMtown01, AMvalley01, HKairport01, HKisland01; HKairport\_GNSS01/02, HKisland\_GNSS01/02 & 11,825\\
Validation & AMtown02, AMvalley02, HKairport02, HKisland02 & 4,207\\
Test & AMtown03, AMvalley03, HKairport03, HKisland03 & 3,285\\
\bottomrule
\end{tabularx}
\end{table}

\begin{table*}[!t]
\centering
\caption{Test Comparison on UAVScenes and SynDrone. L denotes LiDAR, and R denotes RGB. }
\label{tab:main}
\footnotesize
\setlength{\tabcolsep}{7pt}
\renewcommand{\arraystretch}{1.12}
\begin{tabular*}{\textwidth}{@{\extracolsep{\fill}}c c c c c c c c@{}}
\toprule
Method & Input & Params. (M) $\downarrow$ & Latency (ms) $\downarrow$ & \multicolumn{2}{c}{UAVScenes} & \multicolumn{2}{c}{SynDrone}\\
\cmidrule(lr){5-6} \cmidrule(lr){7-8}
& & &
& $\mioufg$ (\%) $\uparrow$ & OA (\%) $\uparrow$
& $\mioufg$ (\%) $\uparrow$ & OA (\%) $\uparrow$\\
\midrule
PointNet++ \cite{qi2017pointnetplusplus} & L & 0.97 & 319.28 & 26.56 & 70.89 & 61.99 & 92.05\\
KPConv \cite{thomas2019kpconv} & L & 3.60 & 234.26 & 35.24 & 80.28 & 62.63 & 96.12\\
PMNet \cite{poliyapram2019a} & R+L & 0.80 & \textbf{2.53} & 57.52 & 89.29 & 61.07 & 94.78\\
2DPASS \cite{yan2022twodpass} & R+L & 26.53 & 19.33 & 69.95 & 94.97 & 63.40 & 94.91\\
IKD-Net \cite{wang2023a} & R+L & 27.08 & 14.13 & 74.88 & 94.17 & 65.66 & 95.13\\
\textbf{\method} & R+L & \textbf{0.48} & 3.36 & \textbf{78.42} & \textbf{95.64} & \textbf{70.50} & \textbf{96.37}\\
\bottomrule
\end{tabular*}

Latency is the batch-size-one FP32 forward time for the stated input protocol. $\mioufg$ and OA are reported separately for each dataset.
\end{table*}

Sequences tagged with the \texttt{Featureless\_GNSS} calibration category are excluded from the default split. In particular, \texttt{HKisland\_GNSS\_Evening} is omitted because its calibration entry is not associated with dense semantic segmentation labels. The pipeline verifies the presence of non-empty LiDAR label directories before constructing the split. The original UAVScenes labels are consolidated into 19 target classes: background and 18 foreground classes. Background participates in training and overall accuracy, whereas foreground mIoU is calculated over the 18 semantic classes.

\textit{SynDrone:} SynDrone is a synthetic multimodal UAV dataset generated with the CARLA simulator and provides RGB, depth, LiDAR, semantic annotations, and camera extrinsics \cite{rizzoli2023syndrone}. We use Town01 under ClearNoon conditions, with an 80-m flight height. The evaluation uses 8,400 training, 1,800 validation, and 1,800 test patches, with 12 foreground categories plus background. The partitions are split by trajectory blocks, with 14 blocks for training and three blocks each for validation and testing. The test partition contains 450 held-out frames. As all partitions come from Town01 under the specified condition, this experiment measures generalization across held-out trajectories within that simulated town rather than transfer across towns or to real scenes.

\subsection{Evaluation Metrics}

For each foreground class $c$, the Intersection over Union (IoU) is defined as:
\begin{equation}
 \IoU_c=\frac{TP_c}{TP_c+FP_c+FN_c},
\end{equation}
where $TP_c$, $FP_c$, and $FN_c$ denote the numbers of true-positive, false-positive, and false-negative point predictions for class $c$, respectively.

The foreground mean Intersection over Union is:
\begin{equation}
 \mioufg=\frac{1}{\nfg}
 \sum_{c=1}^{\nfg}\IoU_c,
 \label{eq:miou}
\end{equation}
where $\nfg$ denotes the number of foreground classes, with $\nfg=18$ for UAVScenes and $\nfg=12$ for SynDrone.

Overall accuracy (OA) is the fraction of correctly classified points over all evaluated points, including background. Foreground mIoU assigns equal weight to each foreground class and is therefore less dominated by frequent classes than OA.

The point budget and evaluation coverage are also distinguished. The sampled training and test representation uses 4,096 points per frame. Dense evaluation processes all camera-visible points in fixed-size chunks and writes the predictions back to their original point indices. In the UAVScenes test split, this covers approximately 71.9 million visible points. A typical frame contains about 21,900 camera-visible points, so several chunks are required for a complete frame.

\subsection{Implementation Details}
The network is implemented in PyTorch 2.2.2 and trained on an NVIDIA RTX 4000 Ada GPU. The complete model is trained for 100 epochs; the component ablations use a 50-epoch schedule. We use AdamW with an initial learning rate of $10^{-3}$, weight decay of $10^{-4}$, cosine decay to $10^{-5}$, batch size four, and mixed-precision training. Baselines are retrained from scratch for 100 epochs using the same splits, class weights, point counts, and three-pass voting protocol, without method-specific tuning. Latency is measured in FP32 for a batch-size-one forward pass over 4,096 points and a $256\times256$ image on the same workstation GPU.

No stochastic color, point-dropout, point-jitter, or geometric augmentation is used in the reported training configuration. These augmentation strategies are therefore not evaluated in this study. The model is evaluated on camera-visible points only. Points outside the camera field of view do not receive image descriptors and are excluded from the multimodal metrics.

\noindent The implementation of \method is available at: \\
\url{https://github.com/saqibalam-datascience/ARISA}.

\section{Results}
The experiments examine benchmark performance, qualitative predictions, the effect of point-conditioned refinement, class-wise behavior, and dense camera-visible point coverage. All numerical comparisons below follow the dataset splits and evaluation protocols defined in Section~\ref{sec:setup}.

\begin{figure*}[!t]
\centering
\subfloat[Model size.\label{fig:tradeoff_params}]{%
\includegraphics[width=0.485\textwidth]{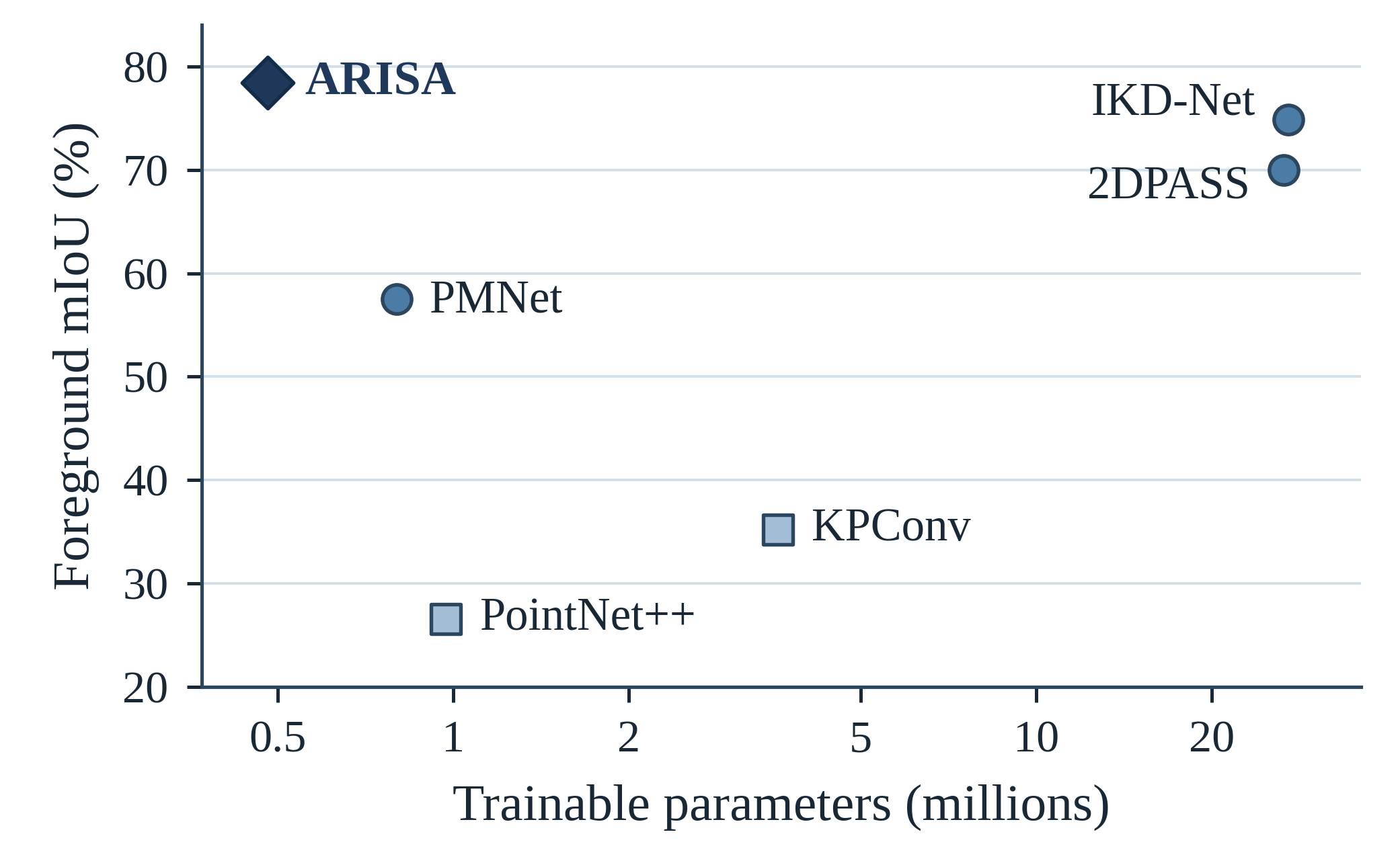}}
\hfill
\subfloat[Inference latency.\label{fig:tradeoff_latency}]{%
\includegraphics[width=0.485\textwidth]{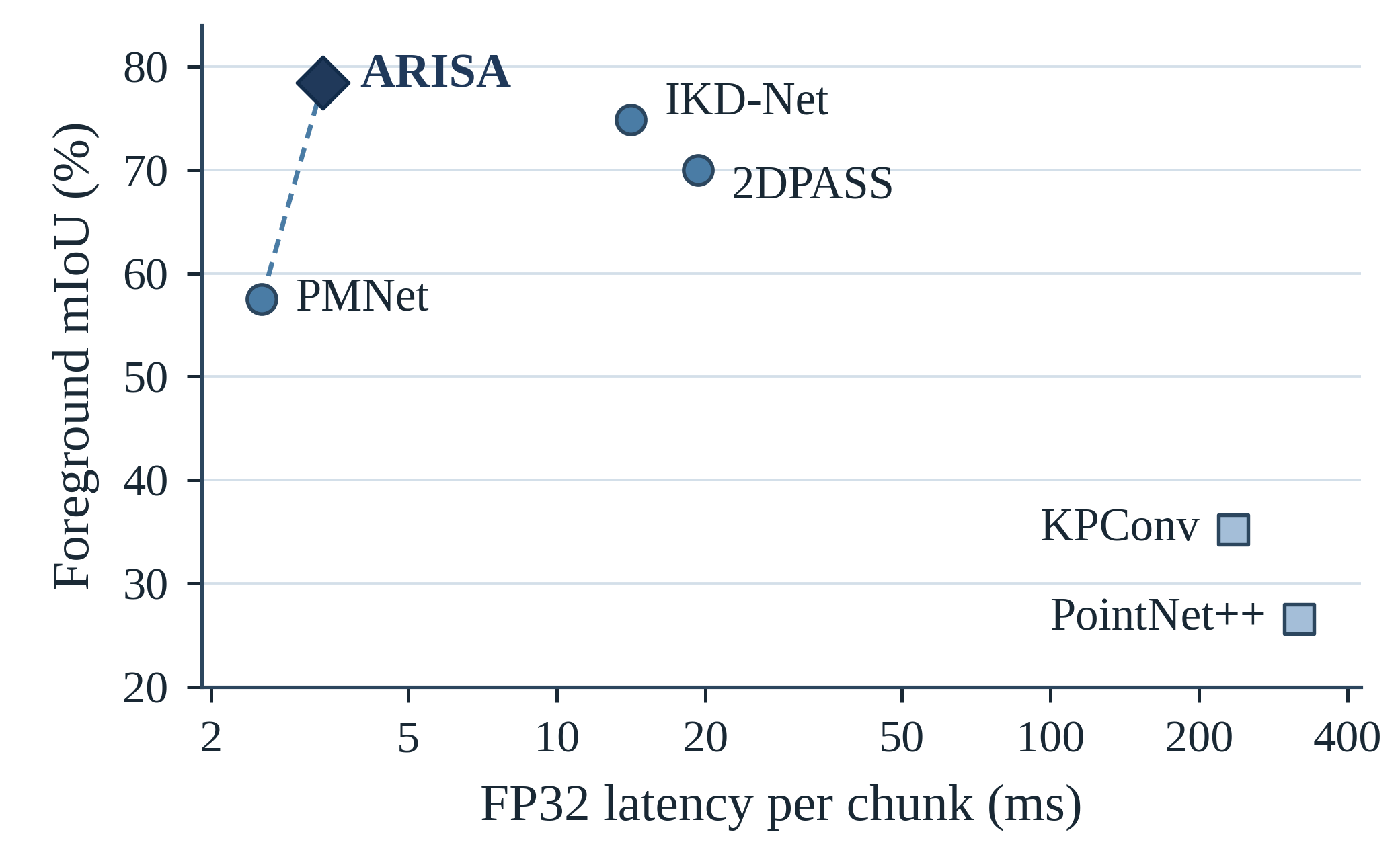}}
\caption{Foreground mIoU versus (a) trainable parameters and (b) FP32 forward latency per chunk on UAVScenes. Both horizontal axes use logarithmic scales. Squares and circles denote LiDAR-only and RGB--LiDAR baselines, respectively. The diamond denotes \method, and the dashed segment connects the non-dominated models in (b).}
\label{fig:tradeoff}
\end{figure*}

\begin{figure*}[!t]
\centering
\subfloat[UAVScenes.]{%
\includegraphics[width=0.485\textwidth]{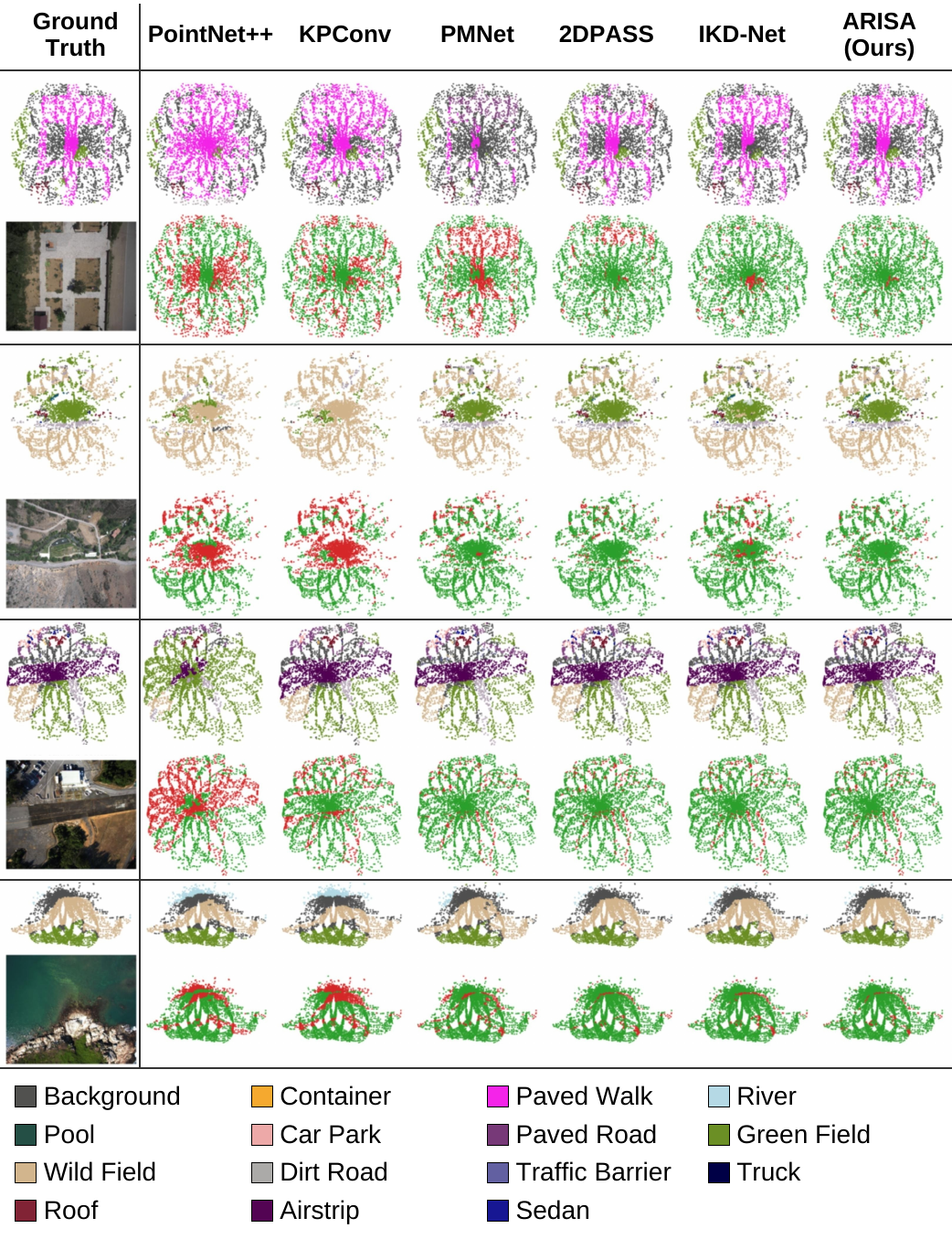}}
\hfill
\subfloat[SynDrone.]{%
\includegraphics[width=0.485\textwidth]{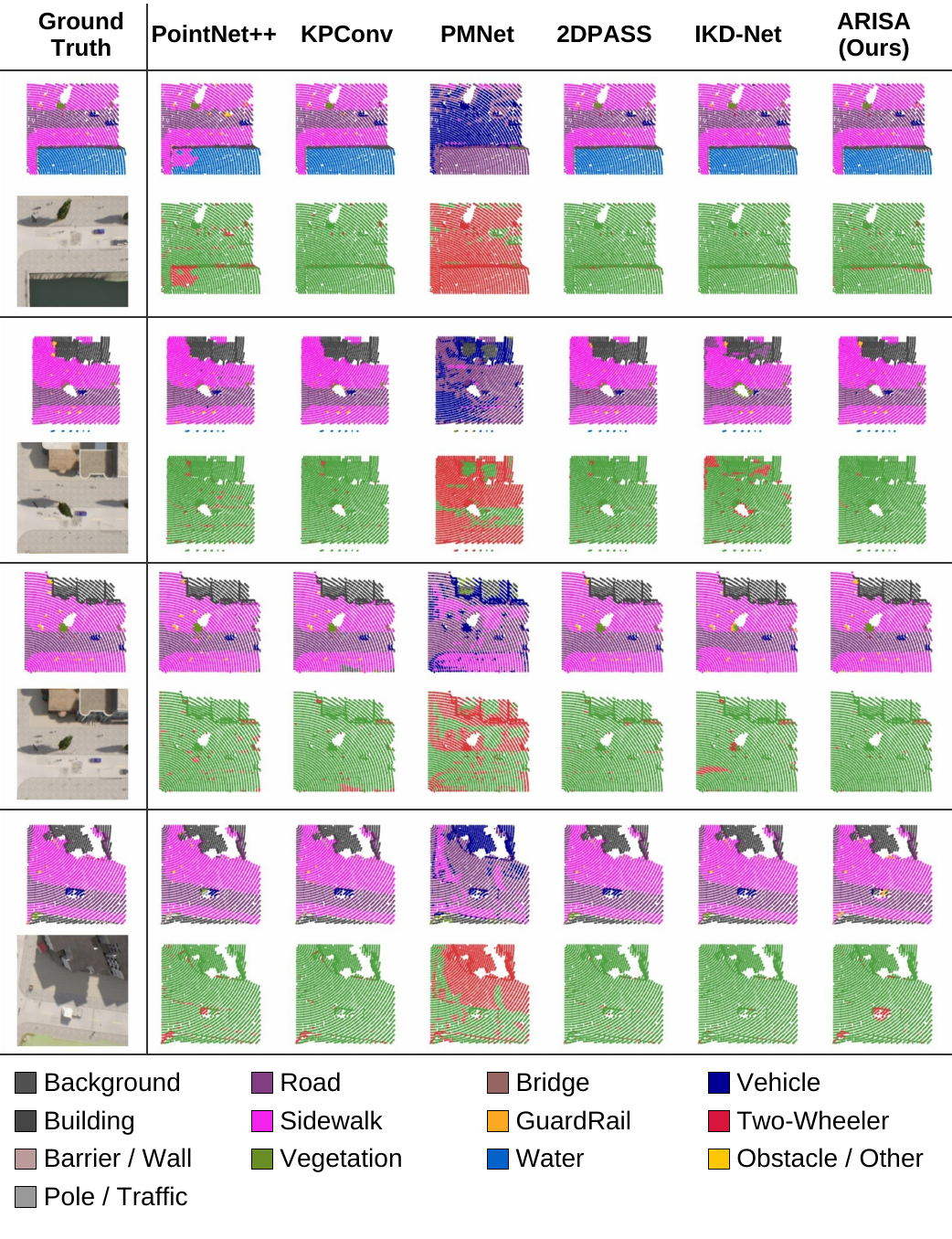}}
\caption{Qualitative comparisons of point-wise semantic predictions on (a) UAVScenes and (b) SynDrone. For each example, the first column shows the ground truth and the corresponding RGB image. The remaining columns show semantic predictions from the six evaluated networks in the upper row and point-wise correctness in the lower row (green: correct, red: incorrect).}
\label{fig:qualitative}
\end{figure*}

\begin{figure}[!tb]
\centering
\includegraphics[width=\columnwidth]{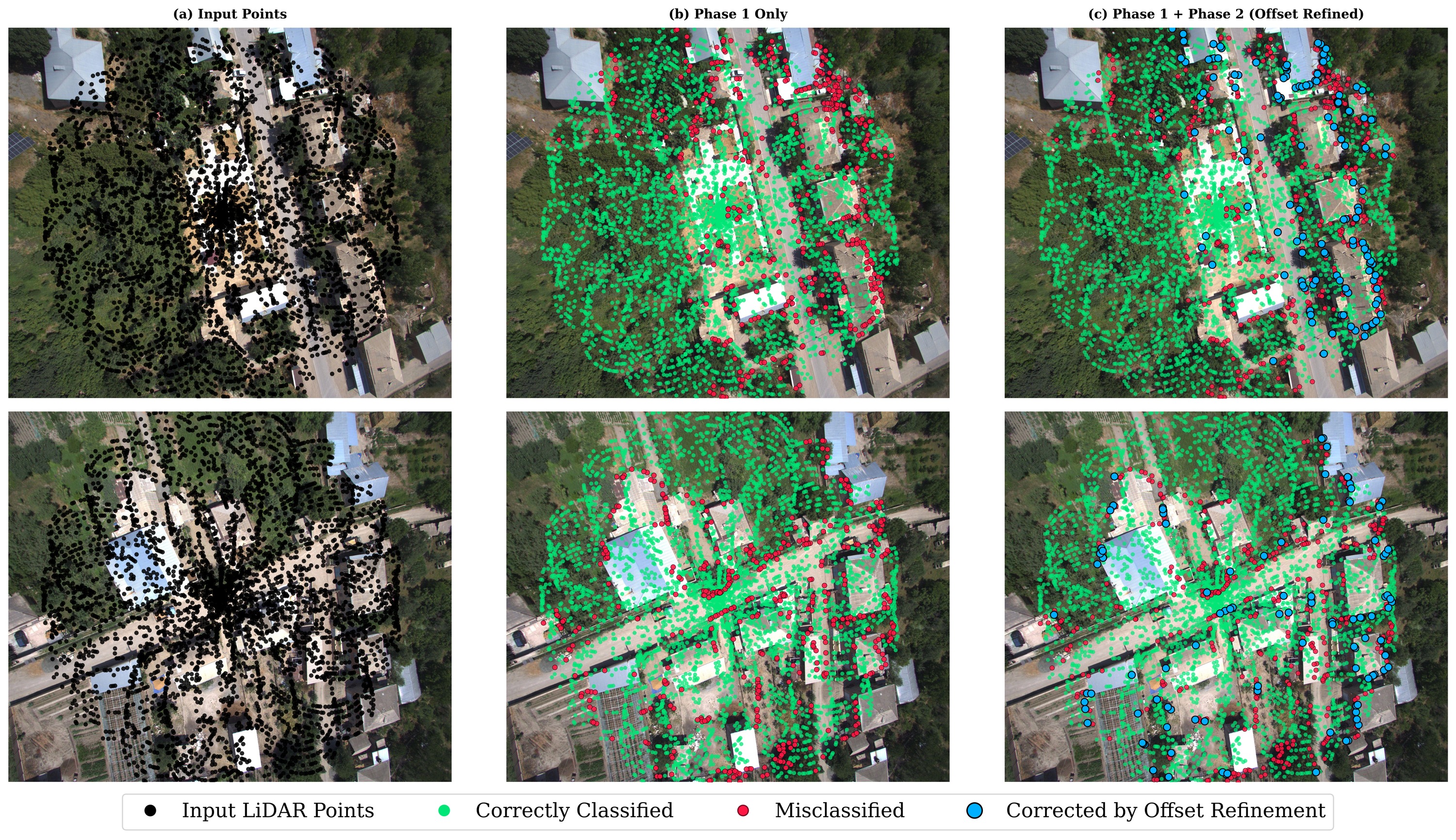}
\caption{Predictions from Phase~1 and Phase~1+Phase~2 (after offset refinement) on two different UAVScenes RGB--LiDAR pairings. Blue points denote points corrected by the second-phase read; green and red denote correct and incorrect predictions, respectively, where the latter are seen near boundaries.}
\label{fig:offset}
\end{figure}

\subsection{Comparison with Baselines}
Table~\ref{tab:main} compares \method with point-cloud and multimodal baselines on UAVScenes and SynDrone. \method obtains the highest $\mioufg$ among the listed methods on both datasets. On UAVScenes, its 78.42\% $\mioufg$ is 3.54 percentage points higher than that of the next-best listed method, IKD-Net (74.88\%). On SynDrone, its 70.50\% $\mioufg$ is 4.84 points higher than IKD-Net (65.66\%). These differences concern the reported evaluation protocols and should not be interpreted as universal rankings beyond the evaluated settings.

Fig.~\ref{fig:tradeoff} compares foreground mIoU with model size and inference latency. With 476,726 trainable parameters, \method uses approximately 1.8\% of the parameters of IKD-Net and reduces the FP32 forward time from 14.13 to 3.36~ms. Although PMNet requires 0.83~ms less per chunk, \method achieves a 20.90 percentage-point improvement in foreground mIoU. These measurements correspond to workstation forward passes and exclude end-to-end UAV processing.

\subsection{Qualitative Comparison}
Fig.~\ref{fig:qualitative} shows qualitative predictions on UAVScenes and SynDrone. Each panel compares ground truth with point-wise predictions from the same set of evaluated baselines. The examples illustrate differences in spatial consistency and object delineation across the displayed scenes. They are representative visual examples, not a replacement for the aggregate test metrics. In particular, a small number of qualitative scenes cannot establish overall generalization or class-wise performance.

\subsection{Point-Conditioned Refinement Examples}
Fig.~\ref{fig:offset} compares the initial prediction with the refined output for two UAVScenes examples. The figure marks points corrected after the second read, together with correctly and incorrectly classified points. The spatial distribution of corrected points is consistent with the motivation for local image resampling: changes are visible near structures and transitions where a calibrated sample can include appearance from an adjacent region. This visualization illustrates the behavior of the refinement module; its contribution is quantified separately by the offset interventions in Table~\ref{tab:ablation}.

\subsection{Component Ablations}
The UAVScenes ablations are summarized in Table~\ref{tab:ablation}. Retrained variants use a 50-epoch schedule and are reported as mean $\pm$ standard deviation over three seeds. The test-time offset interventions are shown separately because they modify the sampling decisions of an already trained model rather than retraining the architecture.

\begin{table}[!tb]
\centering
\caption{Ablation Study on UAVScenes.}
\label{tab:ablation}
\scriptsize
\setlength{\tabcolsep}{3.5pt}
\begin{tabularx}{\columnwidth}{@{}Y c c c c@{}}
\toprule
Setting & Params. & \shortstack{Mean offset\\(px)} & \shortstack{Foreground\\$\mioufg$ (\%)} & OA (\%)\\
\midrule
Full model & 476,726 & $0.153\pm0.004$ & $77.65\pm0.83$ & $95.27\pm0.03$\\
No Phase 2 & 418,355 & -- & $77.16\pm0.47$ & $95.08\pm0.07$\\
Rigid read & 468,276 & -- & $77.28\pm1.11$ & $95.19\pm0.06$\\
Cross-entropy only & 476,726 & $3.043\pm0.128$ & $75.35\pm1.21$ & $95.42\pm0.05$\\
No offset penalty & 476,726 & $3.164\pm0.050$ & $77.55\pm0.61$ & $95.26\pm0.05$\\
\midrule
Offsets zeroed at test time & 476,726 & 0 & $74.15\pm0.64$ & $94.99\pm0.05$\\
Offsets shuffled at test time & 476,726 & $0.153\pm0.004$ & $73.70\pm0.65$ & $94.90\pm0.05$\\
\bottomrule
\end{tabularx}

Retrained variants use a 50-epoch schedule and are reported as mean $\pm$ standard deviation over three seeds. Test-time offset interventions are applied to the trained full model and are listed separately.
\end{table}

Removing Phase 2 during training changes mean $\mioufg$ from 77.65\% to 77.16\%, while replacing the learned read with a rigid read gives 77.28\%. The aggregate changes are modest under this retraining protocol. The test-time interventions provide a more direct test of whether the learned point-specific sampling choices are used at inference: zeroing the offsets reduces $\mioufg$ to 74.15\%, and shuffling the offsets between points reduces it to 73.70\%. Shuffling preserves the offset distribution but breaks the association between each point and its predicted displacement. The larger loss under this intervention is consistent with the role of point-conditioned sampling rather than a shared translation of all sampling locations.

Removing the Lov\'asz term while retaining the cross-entropy objective gives 75.35\% $\mioufg$, despite achieving the highest OA of 95.42\% among the ablation settings. The no-offset-penalty variant reaches 77.55\% $\mioufg$, close to the full model, but its mean displacement increases from 0.153 to $\sim$3.16 pixels. The proportion of predicted displacements exceeding 2.5 pixels increases from 0.19\% to 67.36\% when the offset penalty is removed.

These observations indicate that the offset penalty acts primarily as a locality constraint, while larger displacements do not produce a corresponding improvement in segmentation quality. The ablation results follow the 50-epoch protocol and should not be compared directly with the 100-epoch benchmark results in Table~\ref{tab:main}.

\begin{figure*}[!t]
\centering
\subfloat[Foreground and background.\label{fig:offset_fgbg}]{%
\includegraphics[width=0.485\textwidth]{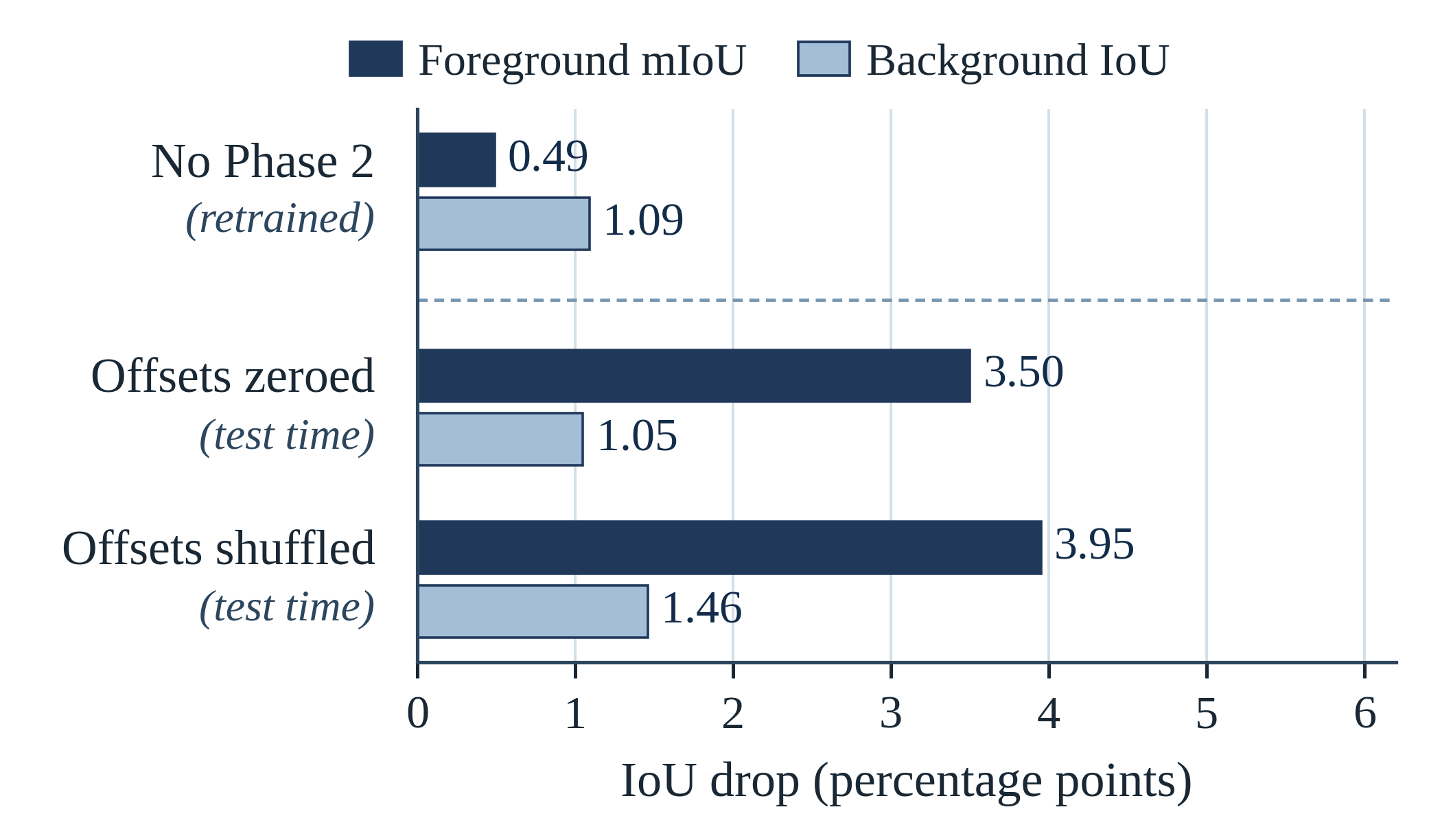}}
\hfill
\subfloat[Boundary and interior regions.\label{fig:offset_boundary}]{%
\includegraphics[width=0.485\textwidth]{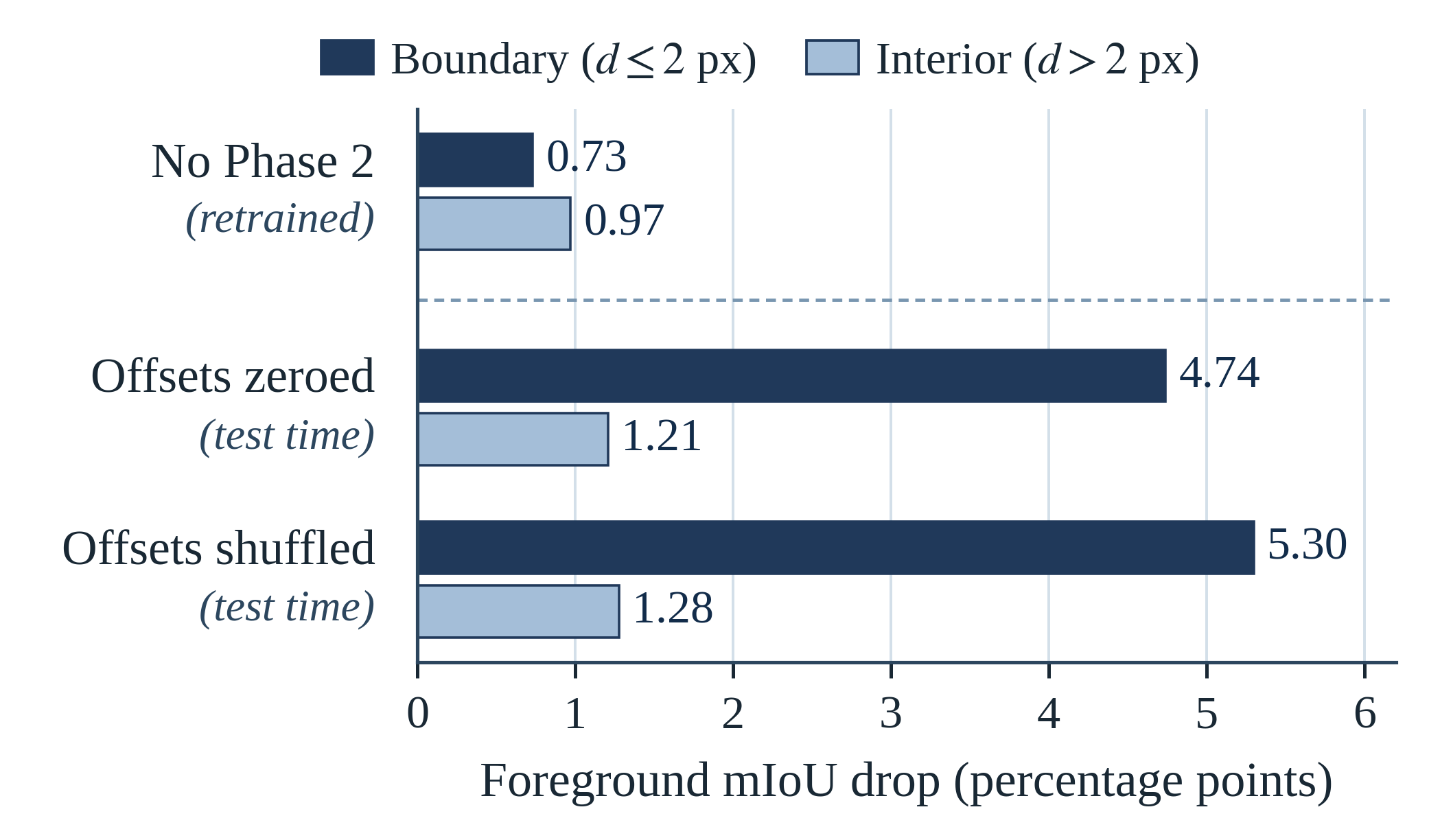}}
\caption{Effect of point-conditioned refinement on UAVScenes under the 50-epoch ablation protocol, averaged over three seeds. (a) Foreground mIoU and background IoU drops relative to the full model. (b) Foreground mIoU drops within and beyond two pixels of the nearest semantic boundary. The dashed separator distinguishes the retrained variant from test-time interventions.}
\label{fig:offset_analysis}
\end{figure*}

\begin{figure*}[!t]
\centering
\includegraphics[width=\textwidth]{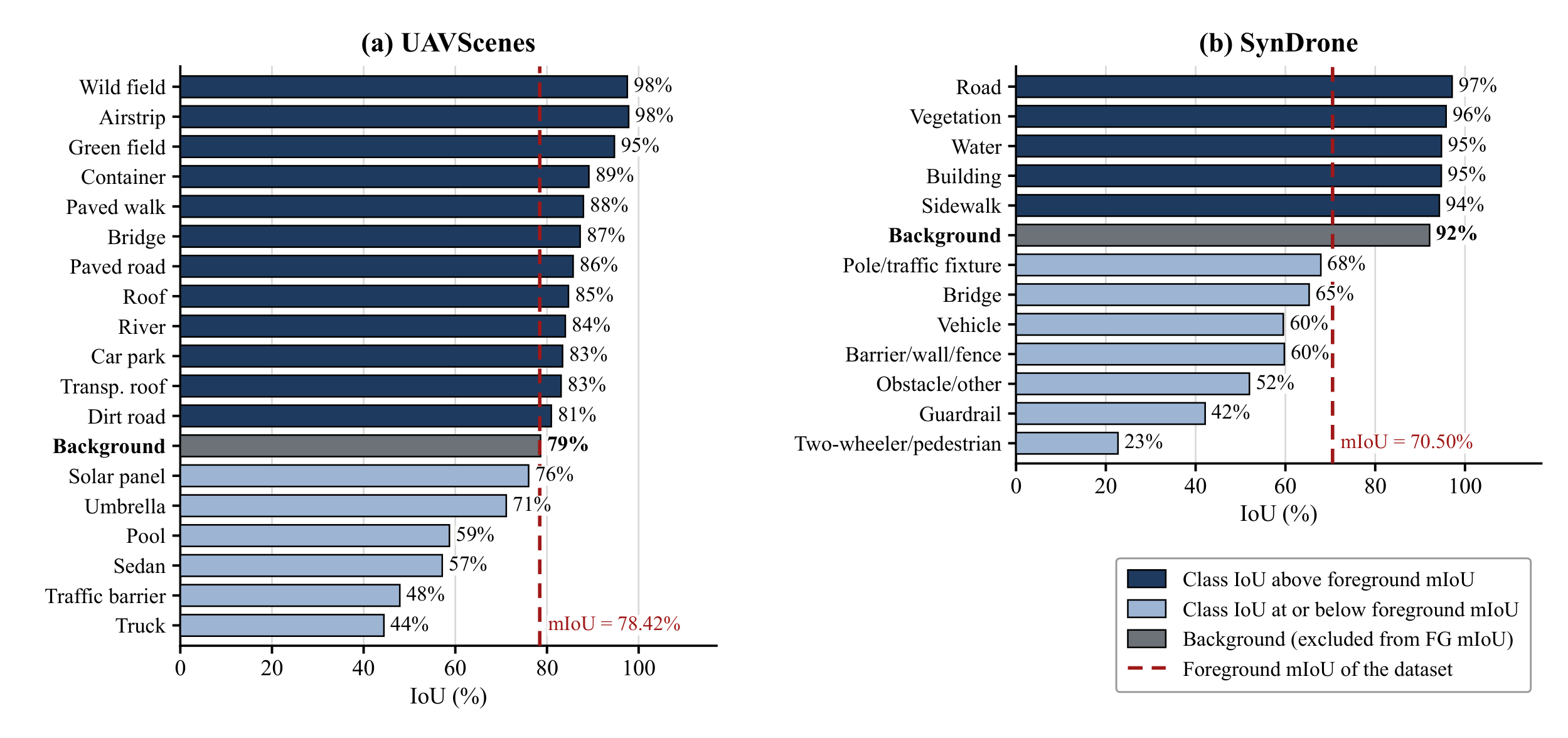}
\caption{Per-class intersection over union on UAVScenes and SynDrone. The dashed reference lines indicate the foreground mIoU $\mioufg$ for each dataset, and darker bars mark classes above it.}
\label{fig:classiou}
\end{figure*}

Fig.~\ref{fig:offset_analysis} further examines the offset interventions reported in Table~\ref{tab:ablation}. Both interventions affect foreground predictions more strongly than background predictions (Fig.~\ref{fig:offset_fgbg}).

For the boundary-distance analysis, $d$ denotes the Euclidean distance from a projected point to the nearest semantic boundary in resized-image coordinates. Points with $d$$\leq$$2$ pixels are classified as boundary points, whereas those with $d$$>$$2$ pixels are classified as interior points. As shown in Fig.~\ref{fig:offset_boundary}, shuffling the offsets reduces foreground mIoU by 5.30 points near semantic boundaries, compared with 1.28 points in interior regions. The corresponding reductions under offset zeroing are 4.74 and 1.21 points, respectively. This spatial dependence is consistent with the refinement examples in Fig.~\ref{fig:offset}.

\subsection{Class-Wise Performance}
Fig.~\ref{fig:classiou} reports per-class IoU for both datasets. On UAVScenes, several large or spatially coherent categories achieve high IoU, while smaller or less frequent categories remain more difficult. The displayed values include 48\% for Traffic Barrier, 44\% for Truck, 57\% for Sedan, and 59\% for Pool. On SynDrone, Road, Vegetation, Water, Building, and Sidewalk are among the stronger categories, while Two-wheeler/Pedestrian is the most difficult displayed category at 23\%. These class-level results complement the aggregate $\mioufg$ and clarify where point-wise prediction remains challenging.

Under the 50-epoch ablation protocol, the class-wise mean offset magnitude is positively associated with the IoU drop under test-time offset zeroing across the 18 UAVScenes foreground classes (Spearman $\rho=0.79$, Pearson $r=0.88$). The association is weaker for the IoU difference relative to the retrained No Phase~2 variant ($\rho=0.50$, $r=0.38$).

Relative to the No Phase~2 and Rigid Read variants, respectively, the full model improves the IoU of Airstrip by 0.59 and 0.17 points and Wild Field by 0.08 and 0.01 points. The corresponding improvements
for Sedan are 5.41 and 4.21 points. These differences illustrate the variation in the contribution of point-conditioned refinement across semantic classes.

\subsection{Full-Frame Coverage}
The dense evaluation processes every camera-visible point rather than predicting only on the fixed sampled subset. In the UAVScenes test partition, this covers approximately 71.9 million points. A typical frame contains about 21,900 visible points and is therefore processed in successive 4,096-point chunks. Single-pass chunking attains the same reported accuracy as three-pass voting while reducing full-frame processing time by approximately 43\%. These full-frame measurements use mixed precision and include projection, filtering, chunking, and label write-back; they are distinct from the FP32 per-chunk latency in Table~\ref{tab:main}. This evaluation demonstrates coverage of the complete camera-visible point set under the reported protocol, not coverage of LiDAR points outside the camera field of view.

\section{Discussion}
The results support the use of a point-conditioned second image read as a compact way to refine multimodal features. The first read supplies appearance at the calibrated projection, and the fused feature conditions the second read. Test-time zeroing and shuffling of the predicted offsets reduce segmentation performance, with shuffling causing the larger reduction. Since the shuffled intervention retains the offset values but breaks their point-wise association, this result is consistent with the importance of selecting the second location from each point's own fused representation.

The ablation results also distinguish the effect of sampling decisions from the effect of adding refinement parameters. Removing Phase 2 during retraining or replacing the learned location with a rigid read produces smaller aggregate changes than disrupting the trained offsets at test time. The no-offset-penalty experiment further indicates that larger displacements do not automatically improve segmentation: the mean offset grows substantially while aggregate mIoU remains close to that of the full model. The bounded, regularized offset is therefore best interpreted as a local sampling adjustment, not as an estimate of physical sensor extrinsics.

The boundary-distance analysis in the short-form evaluation indicates that offset interventions have a stronger effect near semantic boundaries than in interior regions. This observation is consistent with the intended role of the second read: near a class transition, a small change in the sampling location can select appearance from a more semantically consistent region. The bounded offsets therefore act as a local feature-selection mechanism that complements the calibrated projection, rather than as an estimate of physical sensor extrinsics.

The accuracy and model-size results are favorable under the stated protocols. \method has substantially fewer parameters than the larger multimodal baselines and attains higher foreground mIoU on both reported datasets, while its 3.36-ms forward time remains in the low-millisecond range alongside the other compact model, PMNet (Table~\ref{tab:main}). The contribution is therefore a balance of foreground accuracy, model size, and efficiency.

The results suggest several natural directions for future work. Applying the point-conditioned second read to additional sites, weather conditions, and sensor configurations would extend the study to a wider range of acquisition settings, and controlled calibration perturbations would help characterize how the bounded offsets respond to projection discrepancies. The compact point stream could be paired with lightweight local 3D operators to complement the image-driven context, and higher-resolution image features may further benefit small or heterogeneous categories. Finally, onboard measurements on embedded UAV computers would extend the workstation timings reported here toward deployment, building on the favorable accuracy--size trade-off established in this work.

\section{Conclusion}
This work presented \method, a compact RGB--LiDAR network for semantic segmentation of camera-visible UAV LiDAR points. The method begins with a calibrated image read and point--image fusion. The fused representation predicts a bounded, point-specific displacement for a second bilinear read from the same image feature map, and a learnable scalar-weighted residual update integrates the additional appearance information. The shared feature map avoids a second image-encoder pass, and the complete model contains 476,726 trainable parameters.

Under the reported protocols, \method obtains 78.42\% foreground mIoU on UAVScenes and 70.50\% on SynDrone, exceeding the evaluated multimodal baselines in foreground mIoU on both datasets. The model-size comparison shows that these results are achieved with a substantially smaller parameter budget than the largest multimodal baseline. Ablations indicate that point-specific offset decisions contribute to the final predictions, while qualitative and boundary-distance analyses are consistent with a stronger role for the second read near semantic transitions.

The findings support adaptive local image sampling as a lightweight component for RGB--LiDAR fusion in UAV point-cloud segmentation. The approach opens several directions for future work, including evaluation across additional regions, sensors, and weather conditions, study under controlled calibration perturbations, and deployment on onboard UAV hardware.

\section*{Acknowledgment}
This work is supported by the UAEU Collaborative SDGs Research Program Grant and the Mphasis Cognitive Computing Centre of Excellence at IIIT-B. The authors have no conflict of interest.

This work is original. LLMs (ChatGPT, Claude) have been used exclusively for assistance with code debugging and formatting the manuscript.

\newpage

\bibliographystyle{IEEEtran}
\bibliography{references}
\end{document}